\documentclass[10pt,twocolumn,letterpaper]{article}
\usepackage[margin=1in,includefoot]{geometry}
\usepackage[T1]{fontenc}

\usepackage{microtype}
\usepackage{amsmath,amssymb}
\usepackage{graphicx}
\usepackage{adjustbox}
\usepackage{booktabs,tabularx,array,multirow}
\usepackage[font=normalsize,justification=justified,singlelinecheck=false,skip=7pt]{caption}
\usepackage[font=footnotesize,skip=3pt,subrefformat=parens]{subcaption}
\usepackage[numbers,sort&compress]{natbib}
\usepackage[hyphens]{url}
\usepackage[hidelinks]{hyperref}
\usepackage[capitalize]{cleveref}
\makeatletter
\renewcommand{\@maketitle}{%
  \vspace*{26pt}%
  \begingroup
    \centering
    {\Large\bfseries\@title\par}%
    \vspace{10pt}%
    \@author\par
  \endgroup
  \vspace{24pt}%
}
\renewcommand{\section}{%
  \@startsection{section}{1}{\z@}%
    {-2.3ex plus -.5ex minus -.2ex}{.75ex plus .15ex}%
    {\normalfont\large\bfseries\centering}}
\renewcommand{\subsection}{%
  \@startsection{subsection}{2}{\z@}%
    {-1.8ex plus -.4ex minus -.2ex}{.5ex plus .15ex}%
    {\normalfont\bfseries\fontsize{11}{12}\selectfont\raggedright}}
\makeatother

\renewenvironment{abstract}{%
  \begin{list}{}{%
    \setlength{\leftmargin}{10pt}%
    \setlength{\rightmargin}{10pt}%
    \setlength{\topsep}{0pt}%
    \setlength{\parsep}{0pt}%
  }%
  \item\relax
  {\centering\normalsize\bfseries\abstractname\par}%
  \vspace{7pt}%
  \small\noindent\ignorespaces
}{\end{list}}

\newcommand{\paperpdfauthors}{Le Liu, Yiheng Zhang, Zefan Tian, Shizhou Zhang, Yuhang Yang, Yuteng Ye, Xueqiang Lv, Xuan Gao, Di Xu}
\newcommand{\paperauthors}{%
  {\large\bfseries
    Le Liu\textsuperscript{1}, Yiheng Zhang\textsuperscript{1}, Zefan Tian\textsuperscript{2},
    Shizhou Zhang\textsuperscript{1}, Yuhang Yang\textsuperscript{1},\\
    Yuteng Ye\textsuperscript{2}, Xueqiang Lv\textsuperscript{1}, Xuan Gao\textsuperscript{2}, Di Xu\textsuperscript{2}\par}%
  \vspace{4pt}%
  {\normalsize
    \textsuperscript{1}Northwestern Polytechnical University, China\\
    \textsuperscript{2}Huawei Technologies Ltd., China\par}%
}

\newcommand{\papertitle}{ReMemGeo: Recurrent Memory of Geometry for UAV Navigation}
\hypersetup{pdftitle={\papertitle},pdfauthor={\paperpdfauthors}}
\title{\papertitle}
\author{\paperauthors}
\date{}

\begin{document}
\maketitle
\suppressfloats[t]
\begin{abstract}
Language-guided UAV navigation requires integrating current observations with historical spatial information to plan flight paths that meet task requirements and environmental constraints. Existing methods often rely on pretrained vision language models (VLMs) with limited native support for geometry and continuous actions. Memory augmented approaches incorporate historical observations, but structured memory storage can grow with episode length, while sliding windows discard early observations. We propose ReMemGeo-Nav, which learns to retain navigation-relevant spatial information in fixed-size recurrent memory under joint depth reconstruction and navigation supervision. An action network uses this memory to predict continuous 4DoF actions. To strengthen the model’s ability to use historical spatial information in complex navigation tasks, we further introduce ReMemGeo-Bench, a UAV navigation dataset with six task categories covering precise spatial control and history dependent tasks such as navigation under target occlusion and return navigation. ReMemGeo-Nav outperforms the compared models on indoor and outdoor benchmarks. Further training on ReMemGeo-Bench raises success rates on these datasets to 58.25\% and 90.84\%, respectively, while improving performance across all six ReMemGeo-Bench categories.

\end{abstract}

\section{Introduction}
\label{sec:intro}

\begin{figure}[t]
\centering
\includegraphics[width=\columnwidth]{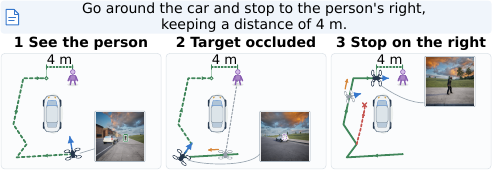}
\caption{\textbf{Spatial constraints and memory in UAV navigation.}
The UAV must retain an earlier spatial reference during occlusion.
Green denotes the reference trajectory and red a schematic error; blue/orange arrows indicate viewing/motion directions.}
\label{fig:navigation_teaser}
\end{figure}

Language-guided navigation enables unmanned aerial vehicles (UAVs) to carry out tasks specified in natural language, including infrastructure inspection and search and rescue~\cite{liu2023aerialvln,wang2025traveluav}.
Instructions may specify distances, altitudes, or the side on which to pass a target.
UAVs can translate in three dimensions independently of their heading, so movement and viewing directions need not align.
As the vehicle moves, apparent object scale, occlusion, and visibility change~\cite{tian2026uavembodied}.
For example,~\cref{fig:navigation_teaser} shows a UAV instructed to go around a car and stop 4 m to a person's right.
While the person is occluded by the car, the UAV must use previously acquired spatial information together with its current position and heading to guide motion toward the required stopping position.
This task couples geometric understanding with memory: the policy must retain the target's spatial location across changing views and use it to satisfy both the distance and directional constraints.

\begin{figure}[t]
\centering
\includegraphics[width=\columnwidth]{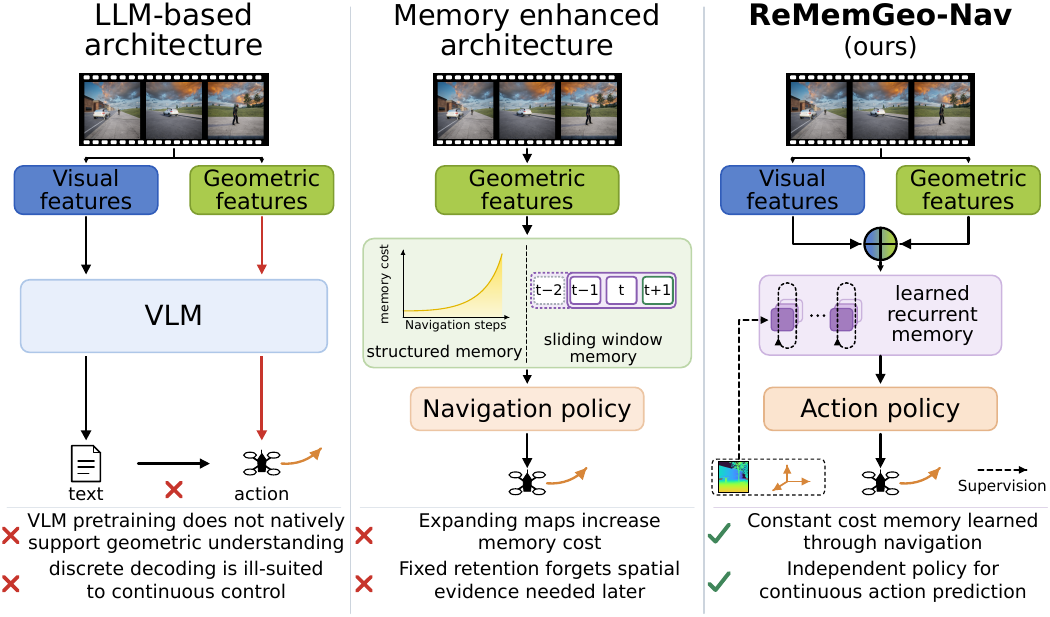}
\caption{\textbf{Spatial information and memory.}
Left: geometric features enter a VLM.
Middle: spatial memory follows prescribed organization rules.
Right: ReMemGeo-Nav's learned recurrent memory supplies spatial evidence to an independent action policy.}
\label{fig:method_comparison}
\end{figure}

To connect instructions with the scene, navigation methods based on vision-language models (VLMs) ground language in visual observations for target recognition and action prediction~\cite{wang2025traveluav,hu2025seepointfly}.
Geometry-enhanced approaches extend this semantic grounding with depth or geometric features, providing cues for estimating distances and relative positions~\cite{sun2026autofly,zeng2026janusvln}.
The left panel of~\cref{fig:method_comparison} illustrates this strategy of supplying geometric features to a VLM.
These features enrich the available spatial evidence, but their inclusion alone does not ensure that the policy learns how to translate it into continuous motion.
Prior research has shown that better geometric representations do not necessarily yield higher task success~\cite{yang2026gfmvla}.
The challenge is therefore to make geometric information useful for continuous control under spatial constraints.
For UAV navigation, this challenge also extends over time: geometry acquired earlier must continue to inform actions after a target leaves view and the vehicle changes position or heading.

Existing methods preserve historical context through explicit maps that organize observations spatially~\cite{zhou2026octmem}, or feature caches retaining selected views, such as initial observations and a recent sliding window~\cite{zeng2026janusvln}.
As illustrated in the middle panel of~\cref{fig:method_comparison}, expanding spatial maps can increase storage costs, whereas bounded temporal windows may discard earlier observations that remain relevant to subsequent decisions.
Learned recurrent states in 3D vision offer an alternative by consolidating observations into compact representations~\cite{wang2025cut3r}.
Navigation, however, requires more than compact storage: recurrent updates must preserve spatial information for later decisions~\cite{li2026rememvla}, and the policy must learn to use it under the current instruction and flight state.

We address these coupled requirements with ReMemGeo-Nav, as illustrated in the right panel of~\cref{fig:method_comparison}, a language-guided UAV navigation framework that jointly learns to maintain spatial memory and use it for continuous control.
Geometry-Grounded Recurrent Memory (GGRM) fuses visual and geometric features into fixed-size recurrent states with learned updates.
An independent action network reads these states alongside the instruction and flight state to generate continuous actions.
Joint navigation supervision and training-only depth reconstruction at current and historical viewpoints guide both geometric information retention and its use for action generation.

Training and evaluation require tasks combining spatial control with dependencies on past observations.
Existing datasets emphasize route following, object search, and multi-stage missions~\cite{liu2023aerialvln,xiao2025uavon,guo2026huge}, or fine-grained flight control~\cite{wang2025uavflow,liu2025indooruav}, but offer limited joint coverage of these requirements.
We introduce ReMemGeo-Bench with six task categories covering precise spatial control, decoupled viewing and movement, target occlusion, multistage execution, and return navigation.
Depth and continuous action labels aligned with visual observations support joint geometric reconstruction and action prediction.
Task-specific success criteria assess spatial constraints and task completion.

We train ReMemGeo-Nav on UAV-Flow-Sim and IndoorUAV-VLA, then continue training on the ReMemGeo-Bench training split to obtain ReMemGeo-Nav$^{+}$.
Evaluating both versions on all three benchmarks, we find that ReMemGeo-Nav outperforms the compared baselines on UAV-Flow-Sim and IndoorUAV-VLA.
ReMemGeo-Nav$^{+}$ further raises their overall success rates to 90.84\% and 58.25\%, respectively, and improves success rate and nDTW across all six ReMemGeo-Bench categories.
Ablations show that removing either recurrent memory or geometric features reduces success rate, supporting the contribution of each.

Our contributions are summarized as follows:
\begin{itemize}
    \item We propose ReMemGeo-Nav, whose GGRM learns to maintain fixed-size recurrent memory of visual and geometric features under joint reconstruction and navigation supervision, without predefined retention rules.
    \item We introduce ReMemGeo-Bench, providing paired geometric and action supervision and task-specific evaluation across six task categories addressing spatial control and historical information use.
    \item Experiments demonstrate improved navigation performance on indoor and outdoor benchmarks, with ablations supporting recurrent memory and geometry and further training on ReMemGeo-Bench yielding additional gains.
\end{itemize}

\section{Related work}
\label{sec:related}

\paragraph{Vision and language navigation.}
Language-guided UAV navigation primarily uses VLMs to ground instructions in aerial observations and predict actions~\cite{wang2025traveluav,gao2026openfly,sun2026autofly,xu2026aerovla,cai2025flightgpt}, or world models to generate actions alongside predictions of future visual observations or latent state transitions~\cite{zhao2026worldvln,zheng2026worldfly}.
Regardless of the modeling route, UAVs must coordinate translation and heading while using prior observations as viewpoints, visibility, and task stages change, motivating geometric perception and spatial memory.

\paragraph{Geometric perception for navigation.}
Depth estimation~\cite{yang2024depthanything,yang2024depthanythingv2} and reconstruction models~\cite{wang2024dust3r,leroy2024mast3r,wang2025vggt,yang2025fast3r,tang2025mvdust3r,lin2026da3} provide spatial cues, with aerial reconstruction addressing large viewpoint differences~\cite{vuong2025aerialmegadepth}.
Geometry augments navigation through explicit spatial representations~\cite{liu2024ver,wang2025dynam3d,huang2026msgnav} or by fusing geometric and visual-semantic features~\cite{sun2026autofly,zeng2026janusvln,yang2026gavln}.
Geometry-enhanced VLM methods often pass geometric tokens to language decoders for reasoning and action generation~\cite{wang2025dynam3d,zeng2026janusvln,wang2026d3dvlp}.
These inputs enrich spatial evidence, but their effective use for continuous translation and heading control still requires an appropriate action-generation mechanism.

\paragraph{Memory for navigation.}
Explicit scene memories organize objects, regions, and landmarks in semantic maps~\cite{zhang2025mapnav,wu2024voronav,zhang2026glmap}, scene graphs~\cite{gu2024conceptgraphs,werby2024hovsg,yin2024sgnav}, or landmark memories~\cite{fan2026airanchor,ning2026lookasidevln,zhang2025citynavagent}.
Such memories can also preserve geometry and positions in spatial maps~\cite{xu2026sbfnav,zhang2026glmap}, including occupancy grids~\cite{yokoyama2024vlfm,wu2024voronav}, voxels, and octrees~\cite{zhang2026apex,zhou2026octmem}.
3D-Mem retrieves multi-view memory snapshots for embodied exploration and reasoning~\cite{yang2025mem}, while GOAT-Bench evaluates scene-memory reuse across successive multimodal navigation goals~\cite{khanna2024goatbench}.
Other approaches retain historical observations as visual tokens or features~\cite{zhang2024navid,zhang2025uninavid,hu2026astranav}, managed through compression, sampling, sliding windows, or bounded queues~\cite{cheng2025navila,wei2026streamvln,zhao2026lightvln}.
Growing maps and histories increase storage costs; bounded caches limit history size, but predefined organization and retention rules may discard evidence needed later.
GGRM retains visual and geometric features in fixed-size recurrent memory whose updates are learned jointly with the navigation policy.

\paragraph{UAV navigation datasets.}
UAV datasets emphasize instruction following and landmark grounding~\cite{lee2025citynav,gao2026openfly,wang2025traveluav}, target search~\cite{xiao2025uavon,pardyl2025flysearch,zhang2026esarbench}, high-level missions~\cite{guo2026huge}, or atomic flight instructions and short indoor trajectories~\cite{wang2025uavflow,liu2025indooruav}.
However, reported task conditions provide limited joint coverage of explicit spatial constraints, decoupled viewing and movement, and spatial information reuse across task stages, target occlusion, and return navigation (\cref{tab:dataset_comparison}).
ReMemGeo-Bench combines these conditions to support training and evaluation.

\section{ReMemGeo-Nav}
\label{sec:method}

\subsection{Problem setup}
\label{sec:problem_setup}

Following language conditioned UAV control and navigation settings~\cite{wang2025uavflow,liu2025indooruav}, we consider a navigation policy predicting three dimensional actions based on language instructions.
At time $t$, the policy receives an instruction $L$, the current RGB observation $I_t$, and flight state $s_t=(x_t^{(0)},y_t^{(0)},z_t^{(0)},\psi_t)$.
The policy directly predicts continuous four degree of freedom (4DoF) actions $a_t=(\Delta x,\Delta y,\Delta z,\Delta\psi)$.
$\Delta x$, $\Delta y$, and $\Delta z$ denote motion translation, while $\Delta\psi$ denotes the change of the view.
Motion direction and viewing direction can vary independently, allowing the UAV to move in a direction different from its viewing direction, as shown in \cref{fig:navigation_teaser}.

\subsection{Framework overview}
\label{sec:overview}

\begin{figure*}[t]
\centering
\includegraphics[width=\textwidth]{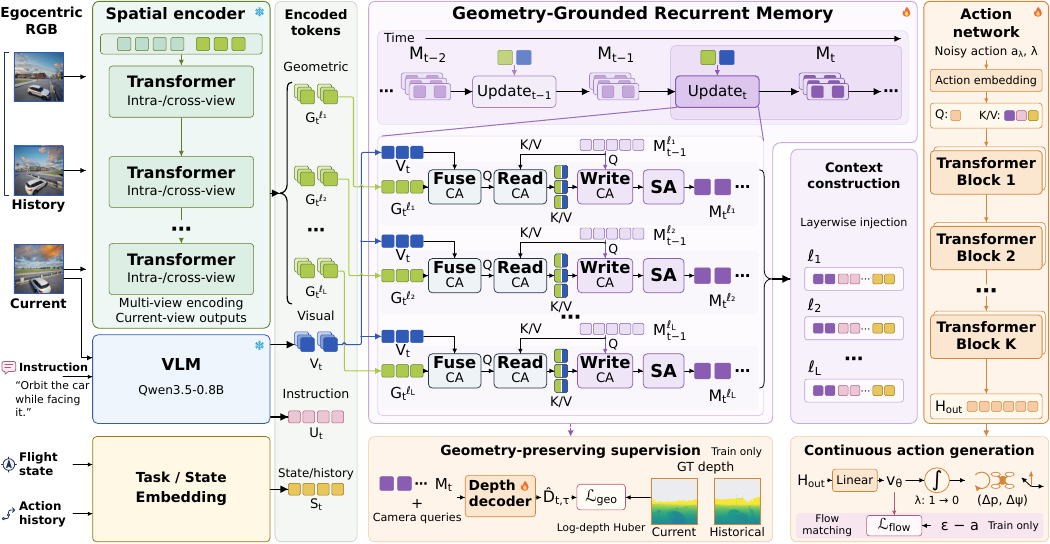}
\caption{\textbf{Overview of ReMemGeo-Nav.}
Geometry Grounded Recurrent Memory fuses multilayer geometric features with visual semantics and maintains spatial evidence across observations through learned recurrent updates.
An independent action network receives this memory through layerwise injection and generates continuous 4DoF actions under task and state conditions.
Geometric and action supervision jointly support spatial information preservation and navigation.}
\label{fig:architecture}
\end{figure*}

ReMemGeo-Nav uses fixed-size recurrent memory to retain spatial information for continuous UAV control (\cref{fig:architecture}).
GGRM learns what spatial information to retain across observations through recurrent updates.
It maintains a separate memory state for each selected spatial encoder layer, incorporating the corresponding geometric features together with VLM visual semantics (\cref{sec:spatial_encoding,sec:recurrent_memory}).
An independent action network reads these states layerwise, conditioned on the instruction, flight state, and motion history, to generate continuous 4DoF actions (\cref{sec:action_generation}).
Navigation supervision guides memory retention and action prediction, while training-only depth reconstruction at current and historical viewpoints encourages geometric preservation (\cref{sec:learning}).

\subsection{Scene encoding and action conditioning}
\label{sec:spatial_encoding}

A spatial encoder jointly processes the current image and historical views to enrich the current geometric estimate.
Only current-view features $G_t^\ell$ from multiple layers $\ell\in\mathcal L$ are passed to GGRM, providing spatial representations from different encoding stages.
Historical views support current geometric estimation, while recurrent memory accumulates information over time.
We instantiate the spatial encoder with DA3-GIANT~\cite{lin2026da3} for its multi-view geometry modeling capability.

The VLM visual encoder provides current-image patch features $V_t$ for associating geometry with scene semantics in GGRM.
Its language decoder produces instruction token representations $U_t$ conditioned on $I_t$ and $L$.
We project $U_t$ and concatenate it with embeddings of the flight state $s_t$ and executed motion history to form $C_t$, which conditions action generation.
We use Qwen3.5-0.8B~\cite{qwen2026model} as a compact vision-language backbone providing visual semantics and image-conditioned instruction representations.

\subsection{Geometry Grounded Recurrent Memory}
\label{sec:recurrent_memory}

We design GGRM to align geometric and semantic features and maintain navigation relevant history at a bounded cost.
Visual geometric fusion associates geometric representations from different encoder layers with scene semantics.
Recurrent updates integrate current and historical information in a fixed size memory, with navigation supervision shaping which information is retained.

To associate scene geometry with visual semantics at each encoding depth, we pair each $G_t^\ell$ with the same visual features $V_t$.
The two feature sequences cover the same image extent with corresponding patch positions and are projected to a common channel width.
Let $\bar G_t^\ell$ and $\bar V_t^\ell$ denote these projections, and $E$ a shared two dimensional positional encoding.
We fuse them through cross attention:
\begin{equation}
 F_t^\ell=\operatorname{CA}_{\mathrm{fuse}}^\ell
 \bigl(\bar G_t^\ell+E,\bar V_t^\ell+E\bigr).
 \label{eq:visual_geometry_fusion}
\end{equation}
Here $\operatorname{CA}(X,Y)$ denotes a cross attention block with $X$ as queries and $Y$ as keys and values, including normalization, residual connections, and feed forward updates.
Using geometric features as queries, the fused representation $F_t^\ell$ preserves the correspondence between geometric tokens and their image locations while incorporating relevant scene semantics, providing memory with both spatial relationships and visual content.

Current fused features alone do not provide persistent storage for previously observed information, while continually appending observations increases storage and processing costs.
Retention governed by predefined spatial partitions or temporal windows may also fail to match subsequent navigation needs~\cite{zhou2026octmem,zeng2026janusvln}.
We therefore integrate new observations with retained history through learned recurrent updates.
To keep information from different encoding stages separately accessible after recurrent compression, we maintain a distinct state $M_t^\ell\in\mathbb R^{N\times d}$ of $N$ memory tokens for each encoder layer $\ell$.
Each state accumulates the fused visual geometric features from its corresponding layer over time, allowing subsequent action blocks to access the history represented at that encoding depth.
The complete memory is $M_t=\{M_t^\ell\}_{\ell\in\mathcal L}$.
Each episode starts from a learned initialization $M_{-1}^\ell$.
As shown in the GGRM module of \cref{fig:architecture}, the fused current view features first read the previous memory:
\begin{equation}
 \widetilde F_t^\ell=
 \operatorname{CA}_{\mathrm{read}}^\ell(F_t^\ell,M_{t-1}^\ell).
 \label{eq:memory_read}
\end{equation}
This brings historical evidence into the representation of the current view.
The previous memory then queries the enhanced features to incorporate the new observation, followed by self-attention refinement:
\begin{equation}
 M_t^\ell=\operatorname{SA}_\ell\!\left(
 \operatorname{CA}_{\mathrm{write}}^\ell(M_{t-1}^\ell,\widetilde F_t^\ell)
 \right).
 \label{eq:memory_write}
\end{equation}
Here $\operatorname{SA}_\ell$ denotes self-attention within the memory.
Memory advances once per observed decision and resets between episodes.

Recurrent updates learn what historical information to retain under navigation supervision, while the fixed number of memory tokens keeps storage and update costs per decision independent of trajectory length.
Maintaining a separate state for each encoder layer keeps geometric and semantic information from different encoding stages accessible throughout recurrent updates.
The updated memories are then supplied to corresponding layers of the independent action network, where they are combined with the instruction and motion conditions for continuous action generation.

\subsection{Memory conditioned action generation}
\label{sec:action_generation}

Language guided UAV navigation requires translation and yaw commands, whereas an LLM decoder is pretrained for text generation through discrete vocabulary tokens.
Its training objective and native output interface are therefore not directly suited to continuous action prediction.
We use an independent Transformer action network trained with flow matching.
At each decision time $t$, it generates a sequence of continuous 4DoF actions conditioned on GGRM's visual geometric memory $M_t$ and the instruction and motion conditions $C_t$.
Starting from noise in action space, the network predicts a conditional vector field that is integrated to produce an action sequence.

During training, let $a$ denote the demonstrated action sequence for the current decision, $\epsilon\sim\mathcal N(0,I)$ standard Gaussian noise of the same shape, and $\lambda\in[0,1]$ the generation time.
Omitting the decision time index $t$, we construct the noisy action sequence $a_\lambda$ and target vector field $u$ as
\begin{equation}
 \begin{gathered}
 a_\lambda=(1-\lambda)a+\lambda\epsilon,\\
 u=\epsilon-a.
 \end{gathered}
 \label{eq:flow_path}
\end{equation}
The action network, parameterized by $\theta$, predicts a vector field $v_\theta(a_\lambda,\lambda;M_t,C_t)$ that is trained to match $u$.

We project the recurrent memories from different encoder depths and supply them to corresponding action blocks, each of which also receives $C_t$.
This makes geometric and semantic evidence from different encoding stages available as action features are progressively refined, rather than restricting motion prediction to the spatial encoder's final representation.

As shown in \cref{fig:architecture}, $a_\lambda$ and $\lambda$ are embedded to initialize action tokens.
Each block forms queries from its action features and separately normalizes and projects the memory, condition, and action features into keys and values, which are concatenated for joint attention.
Attention and feed forward updates refine only the action branch, allowing it to combine retained scene evidence with $C_t$.
The normalized final action features $H_{\mathrm{out}}$ are linearly projected to predict the conditional vector field, which defines the action generation dynamics:
\begin{equation}
 \begin{gathered}
 v_\theta(a_\lambda,\lambda;M_t,C_t)
 =\operatorname{Linear}(H_{\mathrm{out}}),\\
 \frac{\mathrm d a_\lambda}{\mathrm d\lambda}
 =v_\theta(a_\lambda,\lambda;M_t,C_t).
 \end{gathered}
 \label{eq:action_field}
\end{equation}
At inference, we sample $a_1\sim\mathcal N(0,I)$ and integrate from $\lambda=1$ to $0$ to obtain the continuous action sequence.

The resulting policy uses retained spatial relationships and visual semantics under the instruction and motion conditions to determine continuous translation and yaw.

\subsection{Training objectives and strategy}
\label{sec:learning}

\paragraph{Joint supervision.}
A conditional flow matching loss $\mathcal L_{\mathrm{flow}}$~\cite{lipman2023flowmatching} trains the action vector field on demonstrated action sequences.
An independent stop head learns termination based on binary cross entropy $\mathcal L_{\mathrm{stop}}$.
To preserve spatial evidence across recurrent updates, a training only decoder reconstructs depths for the current and selected historical views from $M_t$ with a Huber loss $\mathcal L_{\mathrm{geo}}$.
Supervision from both current and past observations helps the memory module retain historical information.
Action and stop supervision further shape how the retained information supports navigation decisions.
The depth decoder is omitted at inference.
The joint objective is
\begin{equation}
 \mathcal L=\mathcal L_{\mathrm{flow}}
 +\lambda_{\mathrm{stop}}\mathcal L_{\mathrm{stop}}
 +\lambda_{\mathrm{geo}}\mathcal L_{\mathrm{geo}},
 \label{eq:loss}
\end{equation}
where $\lambda_{\mathrm{stop}}$ and $\lambda_{\mathrm{geo}}$ balance termination and geometric supervision against action prediction.

\paragraph{Sequence training.}
For a training segment starting at $t_s>0$, we pre-compute its initial memory $M_{t_s-1}^{\mathrm{pre}}$ by replaying preceding observations with the current parameters but without gradients backward.
Let $\mathcal O_{<t_s}$ denote the ordered observations used for replay, $\operatorname{Replay}$ the sequential GGRM updates from the learned initial memory $M_{-1}$, and $\operatorname{sg}$ the stop gradient operator:
\begin{equation}
 M_{t_s-1}^{\mathrm{pre}}
 =\operatorname{sg}\!\left(
 \operatorname{Replay}(M_{-1},\mathcal O_{<t_s})
 \right).
 \label{eq:memory_precompute}
\end{equation}
The training segment starts from this pre-computed memory.
This prevents a segment sampled partway through a trajectory from being treated as a new episode without prior history.
Gradients propagate through the supervised decisions within the segment. 
To address the sparsity of stop signals in trajectories, we assign higher weights to samples with stop labels.

\section{ReMemGeo-Bench}
\label{sec:protocol}

Existing UAV navigation datasets emphasize instruction following and goal reaching, but provide limited coverage of tasks requiring spatial reasoning when movement and viewing directions differ, or the reuse of earlier evidence of navigation.
ReMemGeo-Bench provides training and test sets to enhance and evaluate spatial control and memory use in UAV navigation.

\subsection{Dataset construction}
\label{sec:construction}

\paragraph{Task design.}
We group six task categories by their primary emphasis.
\emph{Navigation emphasizing spatial control} includes prescribed flight motion (S1), target relative positioning (S2), specified side passing (S3), and orbiting (S4). The data trains and evaluates the policy on navigation tasks with geometric constraints on displacement, distance, height, heading, orbit extent, side, and orbit direction.
\emph{Navigation emphasizing memory use} includes multistage composition (M5) and occlude search and return (M6).
M5 combines ordered stages with distinct subgoals and completion conditions.
M6 covers searching occluded target and return to the starting position after completing an outbound task.
These require accumulating search context, retaining target locations, and reusing an earlier spatial reference, respectively.

\paragraph{Data collection and validation.}
Before collection, we define the scene layout, reference pose sequence, stage boundaries, and completion conditions.
The collection follows the reference poses and records RGB, depth, camera calibration, and realized body and camera poses.
Consecutive realized poses yield local continuous 4DoF action labels for 3D translation and yaw.
We use Gemma 4 26B A4B~\cite{gemmateam2026gemma4} to generates instructions from ordered recorded keyframes and verified motion information.
Instructions preserve prescribed motion, target relations, and stage order, omitting reference waypoints outside to avoid data leakage.

Our validation process centers on human inspection of instructions, observations, and recorded motion, supported by automatic checks of data integrity and task consistency.
Human reviewers assess episode quality through an interface that synchronizes instructions, recorded images, depth observations, and trajectories.
Through framewise inspection, they evaluate target references, compliance with spatial constraints, the order and completion of task stages, changes in target visibility, and rendering quality.
For each reviewed episode, reviewers record an acceptance, revision, or rejection decision together with comments explaining their assessment.
Instructions with conflicting distances, directions, or motion order are rejected or regenerated, while rejected episodes are discarded or collected again after the identified issues are corrected.
Automatic checks support this process by verifying observation completeness, calibration, action labels, and trajectory compliance with spatial constraints and completion conditions.

\subsection{Dataset analysis}
\label{sec:dataset_analysis}

\begin{table}[t]
\centering
\caption{\textbf{Comparison of UAV navigation datasets.}
$\checkmark$/$\times$ indicate whether the corresponding dedicated task condition is explicitly documented.}
\label{tab:dataset_comparison}
\begingroup
\setlength{\tabcolsep}{1.2pt}
\renewcommand{\arraystretch}{1.13}
\footnotesize
\begin{adjustbox}{max width=\linewidth}
\begin{tabular}{@{}lcccccc@{}}
\toprule
\textbf{\scriptsize Dataset} & \textbf{\scriptsize DoF} & {\scriptsize\shortstack{\textbf{Spatial}\\\textbf{constraints}}} & {\scriptsize\shortstack{\textbf{View-motion}\\\textbf{decoupling}}} & {\scriptsize\shortstack{\textbf{Multi}\\\textbf{stage}}} & {\scriptsize\shortstack{\textbf{Target}\\\textbf{occlusion}}} & \textbf{\scriptsize Return} \\
\midrule
UAV-Flow-Sim~\cite{wang2025uavflow} & 4 & $\checkmark$ & $\checkmark$ & $\times$ & $\times$ & $\times$ \\
IndoorUAV-VLA~\cite{liu2025indooruav} & 4 & $\times$ & $\checkmark$ & $\times$ & $\times$ & $\times$ \\
HUGE-Bench~\cite{guo2026huge} & 4 & $\checkmark$ & $\times$ & $\checkmark$ & $\times$ & $\checkmark$ \\
AutoFly~\cite{sun2026autofly} & 3 & $\times$ & $\times$ & $\times$ & $\times$ & $\times$ \\
\midrule
\textbf{ReMemGeo-Bench} & \textbf{4} & $\checkmark$ & $\checkmark$ & $\checkmark$ & $\checkmark$ & $\checkmark$ \\
\bottomrule
\end{tabular}
\end{adjustbox}
\endgroup
\end{table}

\begin{table}[t]
\centering
\normalsize
\setlength{\tabcolsep}{1pt}
\caption{\textbf{Results on IndoorUAV-VLA.} SR and nDTW (\%, $\uparrow$) are reported overall and by difficulty using the official evaluation protocol. $\dagger$ marks published WorldVLN results. $+$ denotes further training on the ReMemGeo-Bench training set.}
\label{tab:indooruav-vla}
\newcommand{\IndoorResultRow}[9]{%
\multirow{2}{*}{#1} & SR $\uparrow$ & #2 & #4 & #6 & #8 \\
& nDTW $\uparrow$ & #3 & #5 & #7 & #9 \\
\addlinespace[2pt]
}
\newcommand{\IndoorFinetunedRows}{%
\IndoorResultRow{OpenVLA-UAV~\cite{wang2025uavflow}}{11.54}{2.58}{31.69}{2.99}{2.33}{2.59}{0.28}{1.95}
\IndoorResultRow{$\pi_{0.5}$-UAV~\cite{guo2026huge}}{10.94}{0.11}{32.21}{0.35}{0.90}{0.18}{0.14}{0.06}
\IndoorResultRow{IndoorUAV-$\pi_0$~\cite{liu2025indooruav}}{14.80}{3.33}{35.70}{3.81}{5.58}{2.20}{1.96}{1.90}
}
\newcommand{\IndoorPublishedRows}{%
\IndoorResultRow{WorldVLN$^{\dagger}$~\cite{zhao2026worldvln}}{41.76}{13.48}{49.43}{13.04}{37.72}{14.52}{41.19}{12.80}
}
\newcommand{\IndoorOursRow}{%
\IndoorResultRow{\shortstack[l]{\textbf{ReMemGeo-Nav}\\\textbf{(Ours)}}}{52.56}{19.00}{68.21}{21.95}{45.25}{19.76}{44.37}{10.56}
\IndoorResultRow{\shortstack[l]{\textbf{ReMemGeo-Nav$^{+}$}\\\textbf{(Ours)}}}{\textbf{58.25}}{\textbf{24.42}}{\textbf{75.79}}{\textbf{29.18}}{\textbf{50.26}}{\textbf{24.39}}{\textbf{48.36}}{\textbf{14.62}}
}

\begin{adjustbox}{max width=\linewidth}
\begin{tabular}{@{}llrrrr@{}}
\toprule
Method & Metric & Full & Easy & Medium & Hard \\
\midrule
\IndoorFinetunedRows
\IndoorPublishedRows
\IndoorOursRow
\bottomrule
\end{tabular}
\end{adjustbox}\par
\end{table}

\begin{table*}[t]
\centering
\small
\setlength{\tabcolsep}{1.2pt}
\caption{\textbf{Results on UAV-Flow-Sim.} Category entries give successful/total trials; Trial Ave. and Task Ave. report SR (\%, $\uparrow$). A/D denotes ascend/descend. $\dagger$ marks published WorldVLN results; $+$ denotes further training on the ReMemGeo-Bench training set.}
\label{tab:main}
\newcommand{\UAVFlowMainHeader}{%
\textbf{Method} & \textbf{Approach} & \textbf{Retreat} & \textbf{Pass} & \textbf{Land} & \textbf{Turn} & \textbf{Move} & \textbf{Shift} & \textbf{Rotate} & \textbf{Surround} & \textbf{A/D} & \textbf{Trial Ave. (\%)} & \textbf{Task Ave. (\%)} \\
}
\newcommand{\UAVFlowMainCounts}{%
\#Trials & 42 & 12 & 40 & 54 & 15 & 15 & 49 & 15 & 12 & 19 & 273 & --- \\
}
\newcommand{\UAVFlowMainSRRows}{%
OpenVLA-UAV~\cite{wang2025uavflow} & 10/42 & 2/12 & 1/40 & 34/54 & 10/15 & 11/15 & 2/49 & 1/15 & 1/12 & 6/19 & 28.57 & 29.66 \\
$\pi_{0.5}$-UAV~\cite{guo2026huge} & 22/42 & 2/12 & 2/40 & 6/54 & 7/15 & 7/15 & 0/49 & 1/15 & 0/12 & 1/19 & 17.58 & 19.04 \\
IndoorUAV-$\pi_0$~\cite{liu2025indooruav} & 12/42 & 1/12 & 3/40 & 7/54 & 2/15 & 9/15 & 18/49 & 2/15 & 1/12 & 1/19 & 20.51 & 19.44 \\
WorldVLN$^{\dagger}$~\cite{zhao2026worldvln} & 38/42 & \textbf{12/12} & 23/40 & \textbf{54/54} & 8/15 & 13/15 & 41/49 & 7/15 & 2/12 & \textbf{17/19} & 78.75 & 72.45 \\
\addlinespace[2pt]
\textbf{ReMemGeo-Nav (Ours)} & 34/42 & \textbf{12/12} & 25/40 & 47/54 & 9/15 & 13/15 & 42/49 & 10/15 & \textbf{12/12} & 16/19 & 80.59 & 81.37 \\
\textbf{ReMemGeo-Nav$^{+}$ (Ours)} & \textbf{39/42} & \textbf{12/12} & \textbf{27/40} & 53/54 & \textbf{14/15} & \textbf{15/15} & \textbf{45/49} & \textbf{15/15} & \textbf{12/12} & 16/19 & \textbf{90.84} & \textbf{92.79} \\
}

\begin{adjustbox}{max width=\linewidth}
\begin{tabular}{@{}l*{10}{r}@{\hspace{8pt}}rr@{}}
\toprule
\UAVFlowMainHeader
\UAVFlowMainCounts
\midrule
\UAVFlowMainSRRows
\bottomrule
\end{tabular}
\end{adjustbox}\par
\end{table*}

\begin{figure}[t]
\centering
\captionsetup{skip=3pt}
\begin{subfigure}[b]{0.495\columnwidth}
\centering
\includegraphics[width=\linewidth,keepaspectratio]{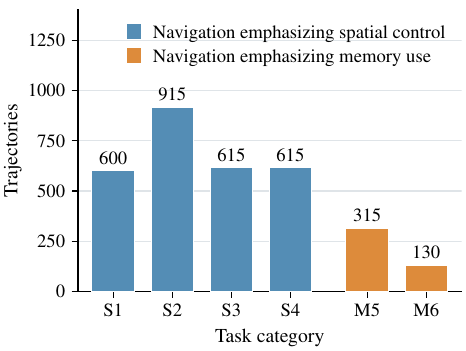}
\caption{Training set ($N=3{,}190$).}
\label{fig:data_distribution_training}
\end{subfigure}\hfill
\begin{subfigure}[b]{0.495\columnwidth}
\centering
\includegraphics[width=\linewidth,keepaspectratio]{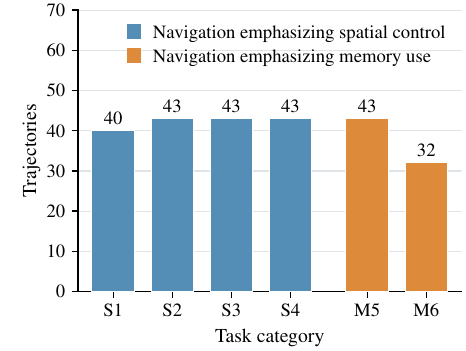}
\caption{Test set ($N=244$).}
\label{fig:data_distribution_test}
\end{subfigure}
\caption{\textbf{Task composition in ReMemGeo-Bench.}
Bars show the trajectory distribution across six categories.}
\label{fig:data_distribution}
\end{figure}

\begin{figure}[t]
\centering
\captionsetup{skip=3pt}
\noindent\makebox[\columnwidth][c]{%
  \includegraphics[width=0.8\columnwidth,keepaspectratio]{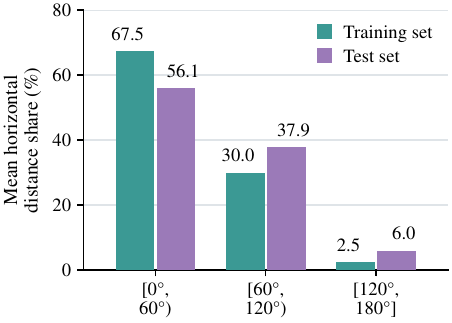}%
}
\caption{Angle between viewing and movement directions.}
\label{fig:view_movement_angle}
\label{fig:motion_direction}
\end{figure}

\Cref{tab:dataset_comparison} compares publicly available UAV navigation datasets, whose reported task conditions provide limited joint coverage of spatial constraints, decoupled viewing and movement, and historical information use.
ReMemGeo-Bench combines these conditions across six task categories.

Of the 3,190 training and 244 test trajectories (\cref{fig:data_distribution}), spatial control accounts for 2,745 and 169, and memory use for 445 and 75, respectively.
To characterize the geometric control conditions provided by ReMemGeo-Bench for policy learning and evaluation, we analyze the angle between motion and viewing directions (\cref{fig:view_movement_angle}).
At each step, we calculate the velocity direction from consecutive UAV positions and compute its angle with the camera viewing direction, then average angles equally across trajectories within each split.
The intervals $[0^\circ, 60^\circ)$, $[60^\circ, 120^\circ)$, and $[120^\circ, 180^\circ]$ account for 67.5\%, 30.0\%, and 2.5\% in the training set, and 56.1\%, 37.9\%, and 6.0\% in the test set, respectively.
This coverage of lateral and backward motion provides training and evaluation cases requiring policies to infer spatial relations and coordinate translation with viewing orientation.

\begin{figure*}[t]
\centering
\captionsetup{skip=3pt}
\begin{subfigure}[t]{0.49\textwidth}
\vspace{0pt}
\centering
\includegraphics[width=\linewidth,keepaspectratio]{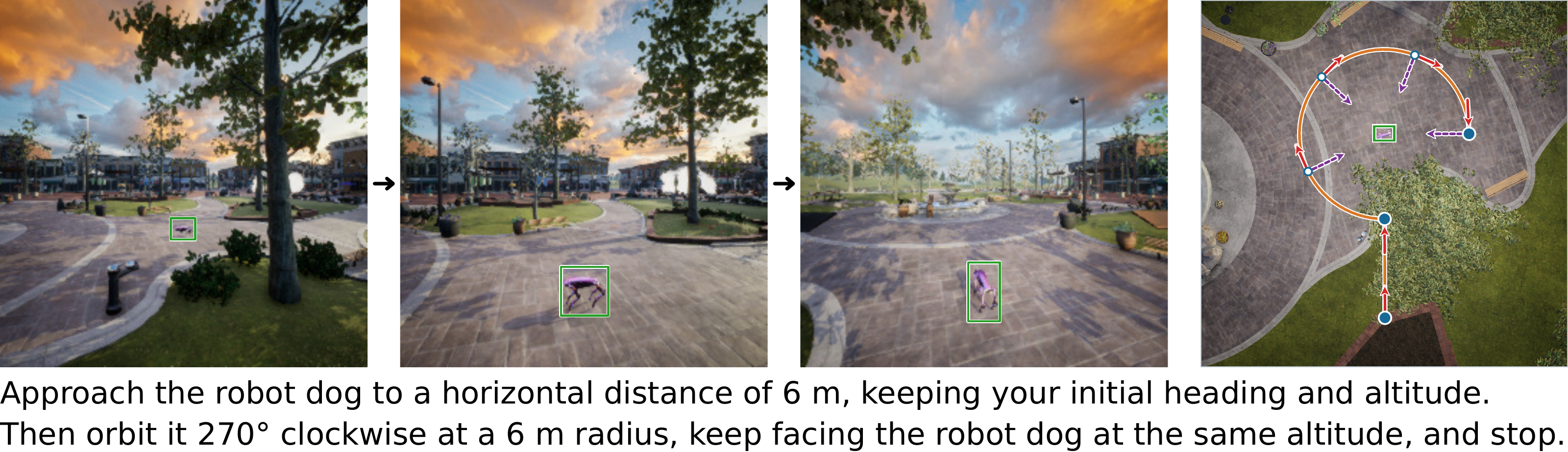}
\caption{Orbiting.}
\label{fig:memory_task_example_orbiting}
\end{subfigure}\hfill
\begin{subfigure}[t]{0.49\textwidth}
\vspace{0pt}
\centering
\includegraphics[width=\linewidth,keepaspectratio]{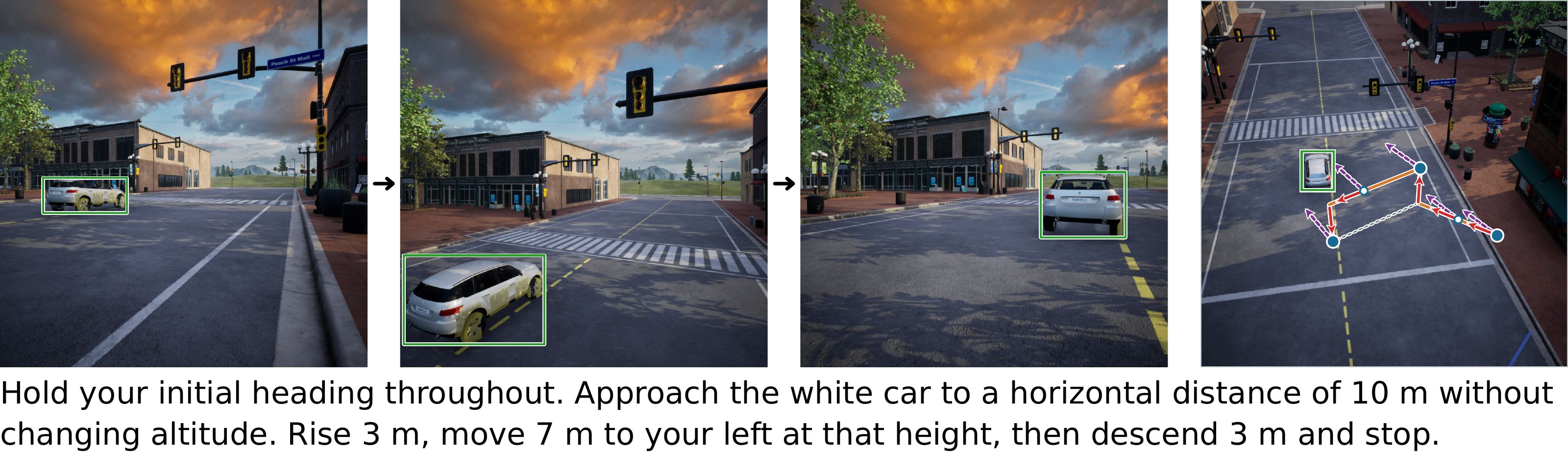}
\caption{Multistage composition.}
\label{fig:memory_task_example_multistage}
\end{subfigure}
\par\vspace{3pt}
\begin{subfigure}[t]{0.49\textwidth}
\vspace{0pt}
\centering
\includegraphics[width=\linewidth,keepaspectratio]{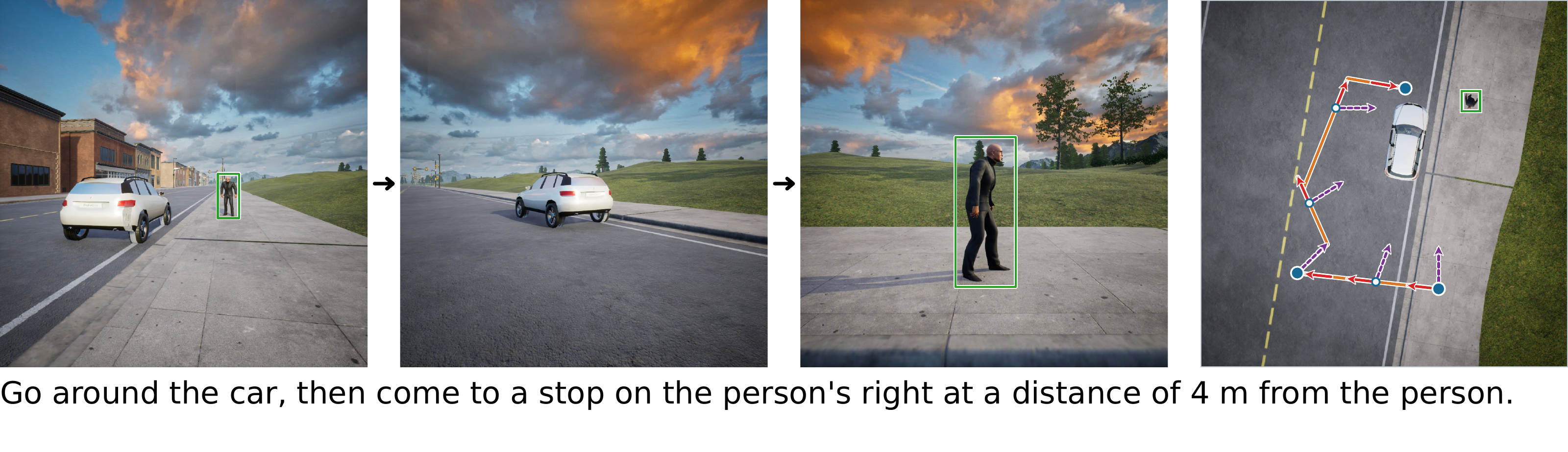}
\caption{Occluded search.}
\label{fig:memory_task_example_occlusion}
\end{subfigure}\hfill
\begin{subfigure}[t]{0.49\textwidth}
\vspace{0pt}
\centering
\includegraphics[width=\linewidth,keepaspectratio]{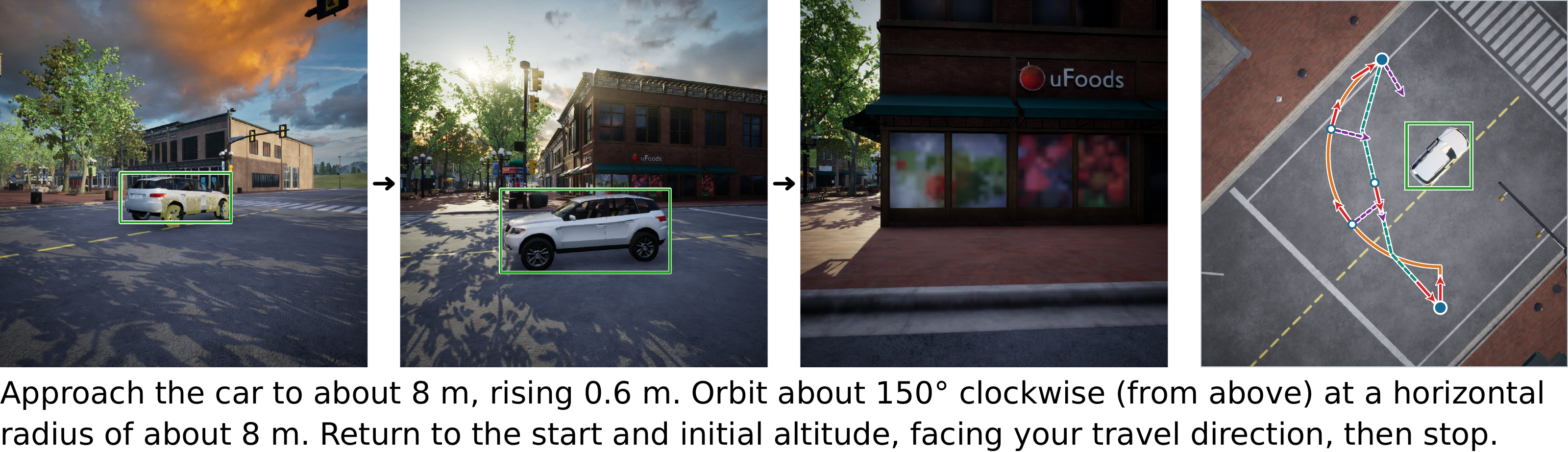}
\caption{Return.}
\label{fig:memory_task_example_return}
\end{subfigure}
\par\vspace{0pt}
\input{fig/qualitative_cases}
\caption{\textbf{Task examples and qualitative comparisons.}
(a--d) ReMemGeo-Bench cases with keyframes, scene trajectories, and instructions; red arrows show movement and purple dashed arrows the viewing direction.
(e--f) Qualitative comparisons on UAV-Flow-Sim and IndoorUAV-VLA test cases, showing reference keyframes and trajectory overlays for circling and multistage navigation.}
\label{fig:memory_task_example}
\end{figure*}

The examples in \Cref{fig:memory_task_example}(a--d) illustrate representative tasks that require precise spatial control and the reuse of previously observed spatial information.
They show orbiting with controlled radius and angular extent while facing the target, as well as multistage approach, ascent, lateral motion, and descent under a fixed heading.
Occluded search requires recalling a previously observed target location to reach a specified relative position despite occlusion, while return uses the remembered starting position and altitude to guide the flight back after completing the outbound task.

\section{Experiments}
\label{sec:experiments}

\subsection{Experimental setup}
\label{sec:implementation}
\label{sec:eval_protocol}

We train ReMemGeo-Nav on the training sets of UAV-Flow-Sim~\cite{wang2025uavflow} and IndoorUAV-VLA~\cite{liu2025indooruav}, keeping DA3-GIANT and Qwen3.5-0.8B frozen.
We select representative publicly available UAV navigation methods as baselines.
We initialize OpenVLA-UAV, IndoorUAV-$\pi_0$, and $\pi_{0.5}$-UAV~\cite{guo2026huge} from their official checkpoints and fine-tune them on the same two datasets.
For WorldVLN, we report the published results obtained by models trained on these datasets~\cite{zhao2026worldvln}.
To assess the benefit of our collected data, we further train ReMemGeo-Nav on the ReMemGeo-Bench training set while keeping the VLM and DA3 frozen.
We refer to the resulting model as ReMemGeo-Nav$^{+}$.
We evaluate on the test sets of UAV-Flow-Sim, IndoorUAV-VLA, and ReMemGeo-Bench, following the official evaluation protocols for the first two datasets.
On ReMemGeo-Bench, we report success rate (SR) and normalized dynamic time warping (nDTW)~\cite{ilharco2019ndtw} for all six task categories.
nDTW measures similarity between the executed and reference trajectories.
Trial Ave. is the total number of successful trials divided by the total number of test trials.
To give each task category equal weight, we additionally report Task Ave. on UAV-Flow-Sim and ReMemGeo-Bench, computed as the unweighted mean of success rates across task categories.

\subsection{Quantitative results}
\label{sec:quantitative}

\begin{table*}[t]
\centering
\small
\setlength{\tabcolsep}{1.0pt}
\caption{\textbf{Results on ReMemGeo-Bench.} Category SR is reported as successful/total trials, while Trial Ave. and Task Ave. report SR in percent. $+$ denotes further training on the ReMemGeo-Bench training set.}
\label{tab:rememgeo-bench}
\begin{adjustbox}{max width=\linewidth}
\begin{tabular}{@{}l@{\hspace{5pt}}*{6}{rr@{\hspace{4pt}}}rr@{}}
\toprule
Model & \multicolumn{2}{c}{S1 (40)} & \multicolumn{2}{c}{S2 (43)} & \multicolumn{2}{c}{S3 (43)} & \multicolumn{2}{c}{S4 (43)} & \multicolumn{2}{c}{M5 (43)} & \multicolumn{2}{c}{M6 (32)} & \multicolumn{1}{c}{Trial Ave.} & \multicolumn{1}{c}{Task Ave.} \\
\cmidrule(lr){2-3}\cmidrule(lr){4-5}\cmidrule(lr){6-7}\cmidrule(lr){8-9}\cmidrule(lr){10-11}\cmidrule(lr){12-13}\cmidrule(lr){14-14}\cmidrule(l){15-15}
& SR $\uparrow$ & nDTW $\uparrow$ & SR $\uparrow$ & nDTW $\uparrow$ & SR $\uparrow$ & nDTW $\uparrow$ & SR $\uparrow$ & nDTW $\uparrow$ & SR $\uparrow$ & nDTW $\uparrow$ & SR $\uparrow$ & nDTW $\uparrow$ & SR $\uparrow$ & SR $\uparrow$ \\
\midrule
ReMemGeo-Nav (Ours) & 6/40 & 4.49 & 2/43 & 3.28 & 4/43 & 3.81 & 1/43 & 2.35 & 2/43 & 3.80 & 1/32 & 1.99 & 6.56\% & 6.51\% \\
ReMemGeo-Nav$^{+}$ (Ours) & 10/40 & 8.60 & 6/43 & 6.06 & 6/43 & 5.14 & 4/43 & 3.82 & 6/43 & 5.90 & 5/32 & 4.82 & 15.16\% & 15.30\% \\
\bottomrule
\end{tabular}
\end{adjustbox}\par
\end{table*}

\begin{table}[tbp]
\centering
\small
\setlength{\tabcolsep}{4pt}
\caption{\textbf{UAV-Flow-Sim ablation results.} Trial Ave. reports SR over all trials; Task Ave. averages SR equally across the ten categories. Both averages are percentages ($\uparrow$).}
\label{tab:ablation}
\newcommand{\UAVFlowAblationHeader}{%
\textbf{Method} & \textbf{Trial Ave. (\%)} & \textbf{Task Ave. (\%)} \\
}
\newcommand{\UAVFlowAblationSRRows}{%
w/o memory & 52.38 & 55.52 \\
w/o spatial features & 54.58 & 56.97 \\
ReMemGeo-Nav (Ours) & \textbf{59.71} & \textbf{61.15} \\
}

\begin{tabular}{@{}lrr@{}}
\toprule
\UAVFlowAblationHeader
\midrule
\UAVFlowAblationSRRows
\bottomrule
\end{tabular}\par
\end{table}

To evaluate our framework for UAV navigation, we compare it with representative baselines on IndoorUAV-VLA and UAV-Flow-Sim, and examine the benefits of further training on ReMemGeo-Bench across all three datasets.
As shown in \cref{tab:indooruav-vla,tab:main}, ReMemGeo-Nav achieves overall SRs of 52.56\% and 80.59\%, exceeding all compared baselines.
OpenVLA, $\pi_0$, and $\pi_{0.5}$ rely on VLMs for task and spatial understanding but lack historical information for navigation.
This limits their ability to retain spatial and historical evidence for continuous motion control.
Because the world model maintains temporal context and allows earlier observations to inform subsequent decisions, WorldVLN achieves stronger results than the three baselines above.
However, predicting future visual states also requires modeling appearance details beyond those needed for navigation, which may interfere with accurate action prediction.
Compared to these methods, ReMemGeo-Nav uses GGRM to fuse visual and geometric features and learn what to retain and update in fixed size recurrent memory.
This keeps memory costs stable without hand designed retention rules and yields the best overall performance on IndoorUAV-VLA and UAV-Flow-Sim.
Further training on ReMemGeo-Bench enhances performance: ReMemGeo-Nav$^{+}$ achieves overall SRs of 58.25\% and 90.84\% on the two public datasets, with leading or competitive performance across task categories.
Its strong results on Rotate and Turn further demonstrate the benefits for spatial control.
\Cref{tab:rememgeo-bench} complements these comparisons by showing improvements in SR and nDTW across all six ReMemGeo-Bench categories.
Together, these results support the effectiveness of our framework and the value of ReMemGeo-Bench for strengthening spatial control and memory in UAV navigation.

\subsection{Qualitative case studies}
\label{sec:qualitative}

\Cref{fig:qualitative_surround,fig:qualitative_staircase} illustrate two demands motivating spatial memory: maintaining target-relative spatial relations during motion and tracking progress across task stages.
In circling, ReMemGeo-Nav follows the reference circle more closely, while OpenVLA-UAV and WorldVLN deviate outward along part of the route.
In staircase navigation, ReMemGeo-Nav approaches before ascending, whereas WorldVLN remains near the initial altitude and IndoorUAV-$\pi_0$ ascends earlier.

\subsection{Ablation study}
\label{sec:ablation_study}

To evaluate the contributions of recurrent memory and spatial features, we conduct ablation studies on the UAV-Flow-Sim dataset.
The \emph{w/o memory} variant replaces recurrent memory with the current fused features, while \emph{w/o spatial features} removes the DA3 spatial feature branch and retains visual features and recurrent memory.
Replacing recurrent memory with current fused features makes the policy rely solely on the current observation for action prediction.
This limits the policy's ability to preserve and reuse earlier scene information as observations change.
Correspondingly, SR decreases from 59.71\% to 52.38\% (\cref{tab:ablation}).
Removing the DA3 branch leaves memory to infer spatial relationships from visual features without dedicated geometric representations.
The memory therefore lacks the additional geometric cues that help the action network determine movement direction, displacement, and orientation, with SR decreasing to 54.58\%.
These results support the necessity of fusing visual and geometric information to construct spatial memory, and learning what to retain and update so that accumulated evidence continues to guide navigation decisions.

\section{Conclusion}
\label{sec:conclusion}
We presented ReMemGeo-Nav, which jointly learns to retain spatial evidence and use it for continuous language-guided UAV control.
Its fixed-size recurrent memory integrates visual semantics and geometry, with navigation supervision and depth reconstruction at current and historical viewpoints guiding information retention and use.
We also introduced ReMemGeo-Bench to train and evaluate spatial control and history-dependent navigation across six task categories.
After further training on ReMemGeo-Bench, ReMemGeo-Nav$^{+}$ achieves success rates of 90.84\% on UAV-Flow-Sim and 58.25\% on IndoorUAV-VLA, exceeding the strongest compared baseline by 12.09 and 16.49 percentage points, respectively.

\bibliographystyle{plain}
\bibliography{main}

\clearpage
\appendix
\setcounter{figure}{0}
\setcounter{table}{0}
\setcounter{equation}{0}
\renewcommand{\thefigure}{S\arabic{figure}}
\renewcommand{\thetable}{S\arabic{table}}
\renewcommand{\theequation}{S\arabic{equation}}
\renewcommand{\theHfigure}{supp.\arabic{figure}}
\renewcommand{\theHtable}{supp.\arabic{table}}
\renewcommand{\theHequation}{supp.\arabic{equation}}
\twocolumn[{%
  \centering
  \pdfbookmark[0]{Supplementary Material}{supplement}
  {\Large\bfseries Supplementary Material\par}
  \vspace{1em}
}]
\section{Model and training settings}
\label{sec:supp_settings}

\subsection{Model configuration and training setup}
\label{sec:supp_model_config}

We use pretrained DA3-GIANT~\cite{lin2026da3} for geometry.
It takes the current RGB frame and up to five earlier views, including the first frame as the reference and the immediately preceding frame when available.
We select additional keyframes to cover changes in position and heading.
Qwen3.5-0.8B~\cite{qwen2026model} encodes the current RGB frame and instruction into visual and language features.
We pad RGB frames to squares and resize DA3 and Qwen vision features to align patch grids before merging visual tokens.

GGRM uses current view features from DA3 layers 19, 27, 33, and 39, with layer specific recurrent states and shared update weights.
In each update, two cross-attention blocks read the previous state and two write the new state, which one self-attention block refines.
Each state feeds four of the 16 Transformer blocks in the action network.

We mix the UAV-Flow-Sim and IndoorUAV-VLA training sets to train ReMemGeo-Nav, OpenVLA-UAV~\cite{wang2025uavflow}, IndoorUAV-$\pi_0$~\cite{liu2025indooruav}, and $\pi_{0.5}$-UAV~\cite{guo2026huge}.
These runs share training and validation splits and the number of optimizer updates for one epoch.
WorldVLN~\cite{zhao2026worldvln} also used both datasets for training.
ReMemGeo-Nav$^{+}$ extends ReMemGeo-Nav with one epoch of training on the ReMemGeo-Bench training split.

\subsection{Further ablation studies}
\label{sec:supp_nav_training}

The main paper examines the contributions of recurrent memory and spatial features on UAV-Flow-Sim.
To assess these contributions across both benchmarks, we train the same two ablation variants on the combined UAV-Flow-Sim and IndoorUAV-VLA training sets, following the same training setup as the full ReMemGeo-Nav model in Sec.~\ref{sec:supp_model_config}.
We compare all three models on both benchmarks.
Table~\ref{tab:supp_uavflow_ablation_osr} reports trial- and task-averaged success rates on UAV-Flow-Sim, and Table~\ref{tab:supp_indooruav_ablation} reports overall and per-difficulty SR and nDTW on IndoorUAV-VLA.

\medskip
\noindent\begin{minipage}{\columnwidth}
\centering
\small
\captionsetup{type=table}
\caption{\textbf{UAV-Flow-Sim ablations.} The table reports success rates (SRs) for ReMemGeo-Nav and both ablation variants.}
\label{tab:supp_uavflow_ablation_osr}
\begin{adjustbox}{max width=\linewidth}
\begin{tabular}{@{}lrr@{}}
\toprule
\textbf{Method} & \textbf{Trial Ave. (\%)} & \textbf{Task Ave. (\%)} \\
\midrule
w/o memory & 44.32 & 57.38 \\
w/o spatial features & 60.81 & 67.50 \\
ReMemGeo-Nav (Ours) & \textbf{80.59} & \textbf{81.37} \\
\bottomrule
\end{tabular}
\end{adjustbox}
\end{minipage}\par

\medskip
\noindent\begin{minipage}{\columnwidth}
\centering
\small
\setlength{\tabcolsep}{1.5pt}
\captionsetup{type=table}
\caption{\textbf{IndoorUAV-VLA ablations.} The table reports success rates (SRs) and nDTW for ReMemGeo-Nav and both ablation variants.}
\label{tab:supp_indooruav_ablation}
\begin{adjustbox}{max width=\linewidth}
\begin{tabular}{@{}llrrrr@{}}
\toprule
\textbf{Method} & \textbf{Metric} & \textbf{Full} & \textbf{Easy} & \textbf{Medium} & \textbf{Hard} \\
\midrule
\multirow{2}{*}{w/o memory} & SR $\uparrow$ & 32.62 & 51.28 & 25.83 & 16.24 \\
 & nDTW $\uparrow$ & 7.10 & 8.73 & 6.93 & 3.84 \\
\addlinespace[2pt]
\multirow{2}{*}{w/o spatial features} & SR $\uparrow$ & 38.73 & 57.28 & 31.27 & 24.84 \\
 & nDTW $\uparrow$ & 12.06 & 14.30 & 12.28 & 6.55 \\
\addlinespace[2pt]
\multirow{2}{*}{ReMemGeo-Nav (Ours)} & SR $\uparrow$ & 52.56 & 68.21 & 45.25 & 44.37 \\
 & nDTW $\uparrow$ & 19.00 & 21.95 & 19.76 & 10.56 \\
\bottomrule
\end{tabular}
\end{adjustbox}
\end{minipage}\par

\section{Evaluation protocols and metrics}
\label{sec:supp_eval}

\subsection{UAV-Flow-Sim}

We follow the official UAV-Flow-Sim evaluation protocol for test episodes and rollout termination. Success rate (SR) is based on fixed endpoint thresholds. The UnrealCV evaluation module feeds back the newly rendered RGB image and the measured UAV state. The scorer determines the controller's stopping point from the recorded pose commands and compares the last commanded pose in the scored prefix with the official reference endpoint. It counts an episode as successful when the 3D Euclidean position error is at most 5\,m and the shortest circular yaw error is at most $15^\circ$. Task Ave.\ gives equal weight to the category level SRs within each benchmark, averaging over ten categories for UAV-Flow-Sim.

\subsection{IndoorUAV-VLA}

We follow the official IndoorUAV-VLA evaluation protocol and use its released SR and nDTW metrics~\cite{liu2025indooruav}. The evaluation module starts Habitat at the pose specified by the episode and initializes each case with the published start image, the currently rendered RGB image, the instruction, and the current pose. It executes one target pose per policy call. The scorer treats the earlier pose in the first consecutive pair with position change below 0.15\,m and yaw change below $15^\circ$ as the stopping point. In the absence of such a pair, it uses the last eligible pose. At this scoring endpoint, success requires a position error below 0.5\,m and a yaw error below $45^\circ$. For nDTW, the scorer aligns the scored prefix to the reference separately in 3D position and yaw, using Euclidean and circular angular costs, respectively. It normalizes each DTW cost by the corresponding reference length before exponentiating its negative. It then takes a weighted mean of the two scores, with weights proportional to $L_{\mathrm{pos}}/2.2$ and $L_{\mathrm{yaw}}$, where the lengths measure travel in meters and accumulated rotation in radians.

\subsection{ReMemGeo-Bench}
\label{sec:supp_eval_rememgeo}

We use the UnrealCV evaluation module for online testing. It starts each rollout from the frozen initial pose and feeds back the newly rendered RGB image and the measured UAV state. To assess a pose, we compare its position and viewing yaw with the reference pose and check both error thresholds. The endpoint comparison uses the last commanded pose in the scored rollout and the final pose of the frozen reference path. Several task categories use poses or visual observations along the executed trajectory to determine success. For specified side passing (S3), in addition to checking the endpoint, we sample poses along the executed trajectory and use their positions relative to the target to verify that the UAV passed it on the instructed side. For orbiting (S4), we uniformly sample five poses along the scored trajectory, including the endpoint. Each pose is evaluated using the distance and yaw constraints of orbiting. A trial succeeds when more than half of the sampled poses meet both thresholds. For multistage composition (M5), we sample the start and end poses of each stage and evaluate each pose using the same thresholds. A trial succeeds when at least half of the sampled poses meet both thresholds. For occlude search and return (M6), we check the spatial constraints in the instruction and use an object detector on the last recorded egocentric image to verify that the UAV observed the specified target. For return trials, the trajectory must also reach the instructed location before returning to the starting position. We compute nDTW using the same procedure as for IndoorUAV-VLA. Task Ave.\ is also computed on ReMemGeo-Bench over six categories.

\section{ReMemGeo-Bench construction and verification}
\label{sec:supp_data}

\subsection{Dataset construction}
\label{sec:supp_data_construction}

We prepare start poses, scene locations, and target assets before collection.
We sample positions on local grids around eight seed poses, vary altitude and heading, and screen the resulting poses using route and observation checks.
The poses that pass can serve directly as start poses for prescribed flight tasks or as scouting viewpoints for target placement.
For tasks involving a target, we place registered assets such as people, robot dogs, and cars and add a separate occluder when required.

Across all six task categories, we construct each reference trajectory from the start pose, heading requirements, ordered stages, and completion conditions.
We sample the trajectory into a sequence of poses for stepwise data collection.
Once the trajectory passes scene and path checks in Unreal, we set the UAV to each sampled pose and record RGB, depth, camera calibration, and the realized poses of the UAV and camera.

Once a capture passes validation, we prompt the annotation model with ordered RGB keyframes, motion, and task conditions to generate an instruction.
The task conditions vary by category. S1 prescribes flight motions, S2--S4 specify target-relative positioning, passing, or orbiting, and M5 orders multiple subgoals.
The M6 prompts emphasize the goal and the observation conditions for search, occlusion, and return.

Both the training and test splits cover all six task categories.
To avoid data leakage in search, occlusion, and return tasks, we state the goal, spatial relations, and completion conditions in the final instructions and omit the expert's waypoints, action count, and route.

\subsection{Verification details}
\label{sec:supp_data_review}

\begin{figure}[!ht]
  \centering
  \includegraphics[width=0.92\columnwidth]{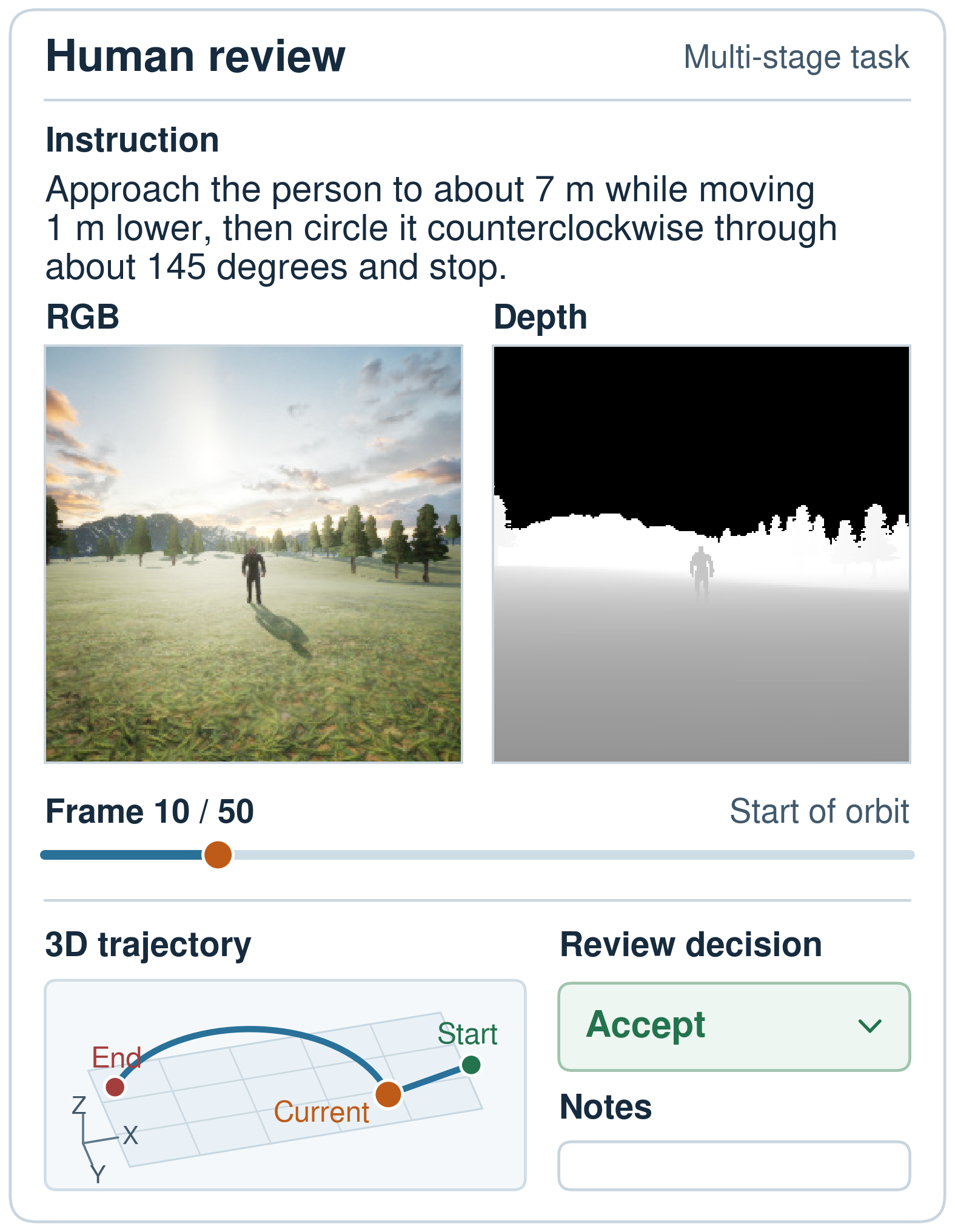}
  \caption{\textbf{Human review panel.} An accepted M5 episode.}
  \label{fig:supp_human_review}
\end{figure}

After automatic screening, two students with computing backgrounds reviewed the remaining episodes.
Using the review panel (Fig.~\ref{fig:supp_human_review}), they read the instruction alongside the RGB and depth frames synchronized with the 3D trajectory.
They checked whether the target was identifiable and whether the motion and stage transitions matched the instruction.
For each episode, they recorded an acceptance, revision, or rejection and linked their notes to the version they reviewed.
Wording issues could be resolved through relabeling, and issues with the recorded demonstration required recollection.

Before human review, we automatically validate the collected trajectories and their recordings.
We check frame completeness and verify that the UAV body and camera poses and the field of view remain stable during each RGB and depth capture.
We recompute the 3D translation and yaw at each step from consecutive realized poses and check each stage against its completion conditions.
For an orbit that begins with an approach, we check the target distance at the end of the approach, then the radius, direction, and sweep of the arc.

We also validate each generated instruction against the task specification and recorded motion.
We compare the instruction with the measured task facts, including the target name, cited frame indices, numerical quantities, directions, and stopping language.

Of the 7,000 episodes collected, automatic checks excluded 2,079 and human review excluded a further 1,487.
The final dataset contains 3,434 episodes.

\begin{samepage}
\section{Limitations}
\label{sec:supp_limitations}

ReMemGeo-Nav achieves strong results in both indoor and outdoor simulation, with leading success rates on IndoorUAV-VLA and UAV-Flow-Sim.
Further training on ReMemGeo-Bench improves performance on both benchmarks.
However, more complex navigation episodes remain challenging.
Training on longer trajectories with extended occlusions could help the policy retain spatial cues, and supervising intermediate subgoal completion could help it track progress through multistage and return tasks.

Our evaluation uses simulated flights with pose feedback from the simulator. Real flights introduce pose estimation errors, motion blur, and delays between sensing and actuation. Evaluating with noisy state estimates and realistic flight dynamics, followed by tests on a physical UAV, would help characterize transfer to real flight.
\end{samepage}

\section{Additional navigation examples}
\label{sec:supp_navigation_examples}
\begin{figure*}[p]
\centering
\captionsetup{skip=5pt}
\includegraphics[width=\linewidth]{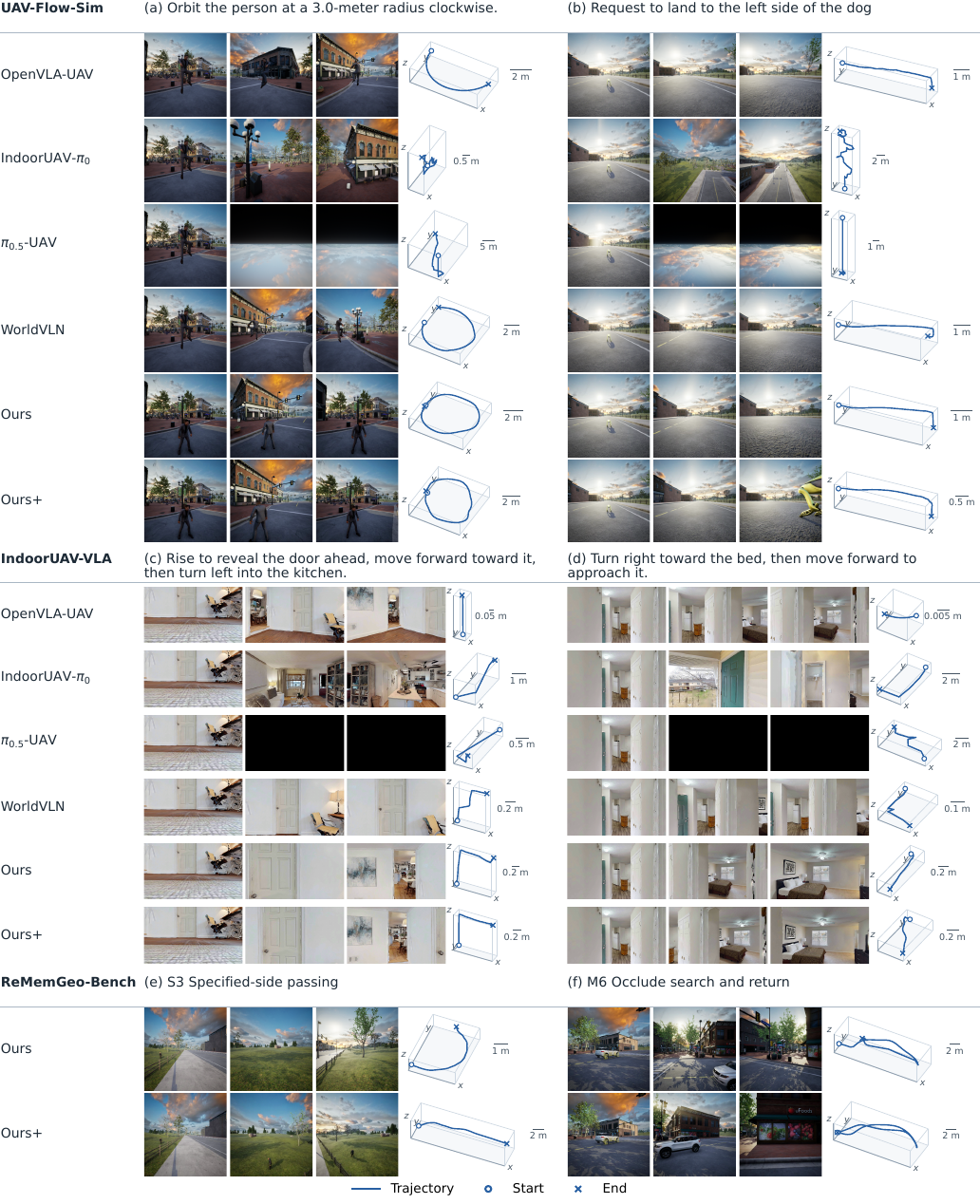}
\caption{\textbf{Additional navigation examples.}}
\label{fig:supp_navigation_examples}
\end{figure*}

\Cref{fig:supp_navigation_examples} pairs three first-person keyframes with the corresponding 3D trajectory for each case. The axes $x$, $y$, and $z$ represent forward, left, and up displacements. Each plot has its own scale bar in meters.

\end{document}